\documentclass[11pt]{article}
\usepackage[letterpaper,margin=1in]{geometry}
\usepackage{amsmath,amssymb,booktabs,graphicx,microtype,hyperref}
\usepackage[T1]{fontenc}
\usepackage{lmodern}
\usepackage{placeins}
\hypersetup{hidelinks,pdfcreator={LaTeX}}
\title{Identifiability Limits and Native Signal Preservation in Physics-Based Pre-Contrast MRI Synthesis}
\author{San Guang\textsuperscript{1}, Ping Zhang\textsuperscript{1}, Fang Shen\textsuperscript{1}, Pu Lun\textsuperscript{1}\\[3pt]
Xin Luo\textsuperscript{1}, Yifan Jin\textsuperscript{2}, Pu Shui\textsuperscript{2}\\[3pt]
{\normalsize \textsuperscript{1}South China University of Technology, Guangzhou, China}\\[3pt]
{\normalsize \textsuperscript{2}Sun Yat-sen University, Guangzhou, China}}
\date{}
\begin{document}
\maketitle
\begin{abstract}
Estimating a missing pre-contrast magnetic resonance image from a post-contrast observation is an underdetermined inverse problem because native relaxation and contrast-agent uptake jointly influence the measured signal. We derive this ambiguity for an idealized spoiled gradient-echo model and investigate the sensitivity of intensity-based reconstruction to native hyperintensity. Five independent simulation seeds generate 300 training phantoms and 1,800 independent test phantoms spanning reference and native-bright conditions, three signal noise levels, and two actual flip angles. Six point estimators include an identity reference, direct quadratic regression, a fitted brightness-based uptake proxy, a deliberately noisy auxiliary uptake proxy, an oracle using true synthetic uptake, and a feasible-interval midpoint. We additionally propagate bounded concentration and signal noise into a feasible pre-contrast intensity interval. At the nominal flip angle and moderate noise, the brightness proxy achieves a mean global absolute error of 0.00303 in the native-bright stress condition, yet its signed error in the nonenhancing native-bright region is $-0.03524$, compared with $-0.00472$ in the reference condition. The oracle achieves a global error of approximately 0.00124. Feasible-set coverage in the stress condition is 97.66 \%, with mean interval width 0.06212 in normalized signal units. These results illustrate why whole-image error may conceal regional suppression and why uncertainty width should accompany coverage. The study uses synthetic phantoms and does not establish clinical diagnostic performance or equivalence to acquired pre-contrast MRI.
\end{abstract}
\textbf{Keywords:} MRI synthesis; spoiled gradient echo; contrast uptake; inverse problem; native hyperintensity; uncertainty
\section{Introduction}
Pre- and post-contrast magnetic resonance images provide different views of tissue signal. In an idealized T1-weighted acquisition, a paramagnetic contrast agent modifies the longitudinal relaxation rate, while the underlying pre-contrast image reflects native tissue properties and acquisition settings. Comparing the two observations is useful because a high post-contrast signal is not itself a direct measurement of contrast uptake. A pre-existing bright region, an enhanced region, or a mixture of tissue components can produce a similar observed intensity. When a pre-contrast acquisition is unavailable, estimating it from the post-contrast image is consequently an inverse problem rather than a conventional denoising problem. The missing observation is not determined by the measured image alone.

This distinction is clinically motivated by the need to interpret contrast-enhanced imaging with a baseline reference. Dynamic contrast-enhanced MRI uses signal models and pharmacokinetic quantities to connect measured time courses with contrast-agent behavior \cite{tofts,sourbron}. Spoiled gradient-echo models make the nonlinear relationship between the longitudinal relaxation rate and signal explicit \cite{spgr,schabel}. Motion and other acquisition artifacts can make a baseline scan difficult to use even when it exists \cite{zaitsev}. A synthesis model may offer a means of constructing an estimate of missing or corrupted information, but its evaluation must distinguish apparent image fidelity from preservation of the native signal. The distinction is important because the estimate may be used in subtraction or another downstream measurement in which a local error can have a disproportionate effect.

Wang et al. propose SPHERE, a staged pre-contrast MRI synthesis approach using a hyperintensity prior, uptake estimation and a contextual reconstruction model \cite{sphere}. Their paper derives a relationship using an idealized spoiled gradient-echo signal and evaluates the staged model on clinical cohorts. The present work is not a reproduction of SPHERE and does not access its patient data or trained networks. Instead, it investigates a minimal inverse problem motivated by that physical relationship: to what extent can a brightness-based estimate distinguish true uptake from native hyperintensity, and what information can be recovered if uptake is known only to lie within a range? We focus on conditions where a model can have low whole-image error yet still systematically alter a small native-bright region. Explicitly separating the two sources of brightness permits a targeted test that is hard to conduct without known ground truth in real data.

The wider context of radiographic evidence generation reinforces this motivation. Xi et al. describe a radiographic world model that links a learned shared state to diagnostic readout and conditional radiograph generation \cite{world}. In a separate study, they investigate report-conditioned spatial grounding for chest radiograph segmentation \cite{grounding}. These works concern radiography, not MR signal physics; they are cited for the broader requirement that generated or spatially inferred evidence should retain the information relevant to its intended use. The present MRI experiment approaches that requirement from the opposite direction: it specifies the forward model, constructs ambiguous observations and measures the errors introduced when a prior selects a particular inverse solution. Neither radiographic work is evaluated as an MRI baseline.

The approach is to construct synthetic two-dimensional phantoms containing textured background tissue and two non-overlapping regions: a native-bright region with no contrast uptake, and an uptake region with an increased post-contrast relaxation rate. Training phantoms have relatively modest native brightness, whereas a stress condition increases the native relaxation rate in the first region without increasing its uptake. A fitted quadratic signal mapping and a fitted brightness-based uptake mapping provide empirical reference methods. An identity reconstruction, an intentionally noisy uptake proxy and an oracle using the true synthetic uptake help interpret the trade-off between preserving native signal and removing enhancement. Finally, a bounded inverse propagates a known concentration range and a specified signal noise margin into a set of feasible pre-contrast intensities. It is a sensitivity interval, not a learned posterior or a validated clinical uncertainty estimate.

This study contributes an explicit scalar non-identifiability derivation, a regional stress test with known native and contrast-induced signal changes, and an evaluation of feasible interval coverage and width under controlled noise and flip-angle mismatch. The experiment is deliberately simple so that the role of physical assumptions and the effect of a brightness prior can be separated. It provides no evidence that synthetic images can replace clinical acquisitions, but offers a computational illustration of the checks needed when pre-contrast generation is used as a source of quantitative evidence.

\section{Related Work}
\subsection{Signal formation and contrast uptake}
The dependence of magnetic resonance signal on relaxation rates, repetition time and flip angle is central to quantitative MR imaging. The spoiled gradient-echo steady-state expression relates the longitudinal relaxation factor to the observed signal \cite{spgr}. A linear relaxivity model relates longitudinal relaxation rate to contrast-agent concentration, subject to physical assumptions regarding the agent and tissue environment. Work on dynamic contrast-enhanced MRI formalizes pharmacokinetic quantities and emphasizes the need for consistent measurement definitions \cite{tofts,sourbron}. Schabel and Parker analyze bias and uncertainty in contrast concentration estimates obtained with spoiled gradient-echo pulse sequences \cite{schabel}. These studies motivate sensitivity analysis rather than the assumption that a measured intensity uniquely specifies a concentration. In practice, signal depends on additional factors including proton density, transmit field variation, transverse relaxation and acquisition-specific gain. The present simulator fixes most of these terms to isolate the ambiguity between native relaxation and uptake. It should not be interpreted as a quantitative model of a particular commercial MPRAGE protocol.

\subsection{Learning-based synthesis and restoration}
Image-to-image methods frequently learn a mapping from an observed image to a target image, using convolutional architectures such as U-Net \cite{unet} or its nested extension \cite{unetpp}. These architectures supply a useful inductive bias for spatial reconstruction. A pre-contrast synthesis system, however, cannot recover uniquely specified information from an observation that does not contain it. Wang et al.'s SPHERE framework decomposes the reconstruction problem into an uptake-estimation stage and an inpainting-like stage informed by brightness \cite{sphere}. Such decomposition can provide structure for optimization and may allow information to be retained in regions with little enhancement. Our simplified brightness proxy isolates a single component of the motivation for such approaches. It is not SPHERE's learned segmentation module, and the measured error of this proxy cannot be attributed to SPHERE. A separate challenge concerns motion-corrupted rather than absent scans, for which existing baseline information might be exploited. Motion artifacts have different origins and correction strategies \cite{zaitsev}; no such artifacts are simulated in this work.

Medical image translation also raises the risk of introducing or suppressing structures when a learned mapping favors images from a target distribution. Cohen et al. discuss hallucinated features under distribution-matching objectives \cite{cohen}. The relevant lesson is that visual plausibility does not guarantee preservation of a particular source feature. Our experiment does not use adversarial learning, but demonstrates an analogous failure of an intensity-only prior in a setting with known ground truth. A quantitative regional measurement is especially informative when the region is small and can contribute little to a global error metric.

\subsection{Spatial evidence and generative representations}
The radiographic world model described by Xi et al. uses a shared internal state for clinical reasoning and report-conditioned evidence generation \cite{world}. A complementary findings-guided segmentation study from Xi et al. uses language to refine spatial evidence in radiographs \cite{grounding}. The tasks differ from MRI inversion in acquisition modality and model architecture. They nevertheless emphasize a common distinction between generating a plausible observation and preserving evidence that supports a specified task. A reconstructed pre-contrast image may appear anatomically plausible but still suppress a native-bright region or leave residual uptake. If it is subtracted from the observed post-contrast image, the regional error directly affects the inferred change. We therefore report native-region signed error and uptake-region absolute error, rather than treating only a whole-image fidelity metric as sufficient. No chest-radiograph data, text encoder or report-conditioned synthesis is included.

\subsection{Fidelity metrics and bounded inverse problems}
Whole-image error and structural image similarity measure different aspects of reconstruction. The structural similarity index compares local luminance, contrast and structure \cite{ssim}. Such metrics can be helpful when reference images are available, but a small critical region can be underrepresented in a global summary. For the present simulator, the regions and their physical roles are known exactly, so the simpler absolute and signed signal differences are directly interpretable. A feasibility interval provides another form of evaluation: given the assumed forward model and a bounded set of plausible latent variables, it describes the set of pre-contrast values compatible with the observation. Unlike a probability distribution learned from data, a deterministic set does not specify the relative likelihood of its members. It can be broad even when a point estimator performs well in a particular population. Coverage alone is therefore not a measure of usefulness, and we report interval width together with coverage. The set is conditional on the stated assumptions, including the noise envelope and concentration bound. Its validity under scanner mismatch is evaluated empirically rather than asserted.

\section{Methods}
\subsection{Idealized forward model}
Let $R_1=1/T_1$ be the longitudinal relaxation rate in inverse seconds, $C$ the contrast concentration in mM, and $r_1$ the longitudinal relaxivity. We assume ideal spoiling, unit equilibrium signal and negligible transverse decay. With repetition time $T_R$ and flip angle $\alpha$,
\begin{equation}
 g_\alpha(R)=\sin\alpha\,\frac{1-e^{-T_RR}}{1-\cos\alpha\,e^{-T_RR}}.
\end{equation}
The noiseless signals are $S_0=g_\alpha(R_0)$ and $S_1=g_\alpha(R_0+r_1C)$. The measured post-contrast signal is $Z=S_1+\epsilon$, with independent Gaussian signal noise $\epsilon\sim N(0,\sigma^2)$ in the simulation. We use $T_R=0.012$ s, nominal $\alpha=15^\circ$, and $r_1=4\ \mathrm{s}^{-1}\mathrm{mM}^{-1}$. These are chosen simulator parameters, not a clinical acquisition recommendation. For $0<s<\sin\alpha$, the inverse of $g$ is
\begin{equation}
 h_\alpha(s)=-\frac1{T_R}\log\frac{\sin\alpha-s}{\sin\alpha-s\cos\alpha}.
\end{equation}
Numerical inputs to the inverse are clipped into its open domain and rates used to synthesize pre-contrast signals are clipped to $[0.05,5]$ s$^{-1}$.

\subsection{Non-identifiability and interval construction}
For a fixed noiseless signal $S_1$, $h_\alpha(S_1)$ determines the post-contrast rate, but does not separately determine $R_0$ and $C$. For every concentration $c$ in a feasible interval for which $R_0=h_\alpha(S_1)-r_1c$ remains physically admissible, the same post-contrast observation is obtained. Thus the inverse mapping is non-injective even with known acquisition parameters. In particular, two voxels with different native relaxation rates and uptake can have equal $S_1$. An intensity-only estimator must assign the same output to equal inputs, so it cannot be correct for both if their pre-contrast signals differ. Spatial context can introduce information through prior assumptions but cannot eliminate this algebraic ambiguity in the measurement itself.

We suppose the concentration is bounded by $0\leq C\leq C_{\max}=0.6$ mM and use the signal envelope $[Z-1.96\sigma,Z+1.96\sigma]$. Let $\operatorname{clip}_R$ denote the rate constraint used above. Because $g_\alpha$ and its inverse are increasing on the valid signal domain, we form
\begin{align}
 L&=g_\alpha\{\operatorname{clip}_R[h_\alpha(Z-1.96\sigma)-r_1C_{\max}]\},\\
 H&=g_\alpha\{\operatorname{clip}_R[h_\alpha(Z+1.96\sigma)]\}.
\end{align}
If the nominal forward model is correct, the true rate and concentration satisfy the constraints, and the actual noiseless post-contrast signal lies inside the envelope, then the true pre-contrast signal lies inside $[L,H]$. The Gaussian envelope has approximately 95\% marginal probability; the feasible interval may cover more because it permits a range of concentrations. This is not a simultaneous 95\% confidence band for the entire image and does not provide posterior probabilities. No claim of coverage is made under a violated forward model or concentration bound. The midpoint $(L+H)/2$ is included as an illustrative point rule, not an optimal reconstruction.

\subsection{Synthetic phantoms and perturbations}
Each 64 by 64 array contains a fixed elliptical field of view. A Gaussian-smoothed normal random texture is standardized and scaled around a baseline rate of 0.85 s$^{-1}$, with clipping to $[0.5,1.2]$ s$^{-1}$ before regional modification. Two disks are placed within the field with random centers in $[-0.4,0.4]^2$ and radii in $[0.13,0.22]$ in normalized coordinates. The second center is resampled until the two disks are separated. The first disk is native-bright: in training and reference testing, its rate is increased by a uniform random quantity between 0.15 and 0.35 s$^{-1}$; in the native-bright stress condition this increment is 0.75 to 1.3 s$^{-1}$. Contrast concentration in the second disk is sampled uniformly between 0.18 and 0.55 mM, smoothed with a Gaussian of standard deviation 0.9 pixels, and reset to zero in the native disk and outside the field of view. Thus the native region contains no uptake by construction. The uptake mask is the original second disk, so its error is evaluated in a known region of interest rather than a thresholded prediction.

For each of five independent seeds (601--605), 60 reference phantoms with noiseless nominal-angle observations are generated for fitting the two empirical mappings. Test data are generated independently for each combination of native-bright status, noise standard deviation (0, 0.0015 or 0.004 in normalized signal units) and actual acquisition angle (15 or 12 degrees). There are 30 test phantoms per combination per seed, giving 1,800 test phantoms in total. The nominal inverse always assumes 15 degrees; with an actual 12-degree angle, both the synthetic reference and observed signal are generated at that actual angle. This measures parameter mismatch in the inverse, not a cross-sequence image translation task. Test cases are shared among estimators within a combination, but new phantoms are drawn for each combination. No patient images or real scan measurements are used.

\subsection{Point estimation baselines}
Six methods are evaluated. Identity uses the measured post-contrast signal without alteration. Direct quadratic fits ordinary least squares to the pooled training pixels with regressors $[Z,Z^2]$ and an intercept, targeting the simulated noiseless pre-contrast signal. Brightness proxy fits the same polynomial design to the known synthetic concentration, clips the resulting estimate to $[0,C_{\max}]$, and applies the nominal physical inverse. This is an intensity-only fitted proxy, not a learned spatial segmentation network. Noisy uptake proxy uses the true synthetic concentration plus independent Gaussian perturbation of standard deviation 0.10 mM, clipped to the same range, followed by the nominal inverse. This is a deliberately artificial auxiliary-information comparator; it is not an actual additional MRI acquisition or a model prediction from the post-contrast image. Oracle uptake uses true concentration with the nominal inverse, so it isolates signal noise and model mismatch. Finally, the interval midpoint uses the feasible set defined above. Neither oracle nor noisy proxy represents a post-contrast-only deployable method. The direct and brightness models are fitted once per seed and reused across test conditions without refitting.

\subsection{Metrics and aggregation}
For a point estimate $\widehat S$, the field-of-view mean absolute error is $\mathrm{MAE}=|\Omega|^{-1}\sum_{v\in\Omega}|\widehat S_v-S_{0v}|$. We additionally compute root mean square error, signed mean error in the native-bright disk $\Omega_N$, and mean absolute error in the uptake disk $\Omega_U$. Negative native-region error signifies suppression of native signal, not improved removal of enhancement. Interval coverage is the fraction of pixels with true pre-contrast signal in the feasible interval, and interval width is the mean of $H-L$. These two quantities characterize the same interval regardless of the point estimator and are not independent replications across methods. Metrics are averaged first within each phantom, then over the 30 cases in each seed-condition, then across the five seeds. No pixel-level independence assumption or clinical confidence interval is used. All signal values are normalized arbitrary units. The experiment was not preregistered.

\section{Results}
\begin{table}[htbp]\centering\small
\caption{Point-estimation error in normalized signal units at noise SD 0.0015 and nominal angle. Negative native bias indicates suppression.}\label{tab:err}
\begin{tabular}{lrrr}\toprule
Condition / estimator & Global MAE & Native bias & Uptake MAE \\
\midrule
Ref.: Identity & 0.00337 & -0.00001 & 0.04961 \\
Ref.: Direct quadratic & 0.00184 & -0.00455 & 0.00902 \\
Ref.: Brightness proxy & 0.00183 & -0.00472 & 0.00799 \\
Ref.: Noisy uptake proxy & 0.01067 & -0.00866 & 0.01726 \\
Ref.: Oracle uptake & 0.00124 & -0.00001 & 0.00216 \\
Ref.: Interval midpoint & 0.02549 & -0.03238 & 0.00784 \\
Bright: Identity & 0.00336 & -0.00002 & 0.05127 \\
Bright: Direct quadratic & 0.00301 & -0.03402 & 0.00885 \\
Bright: Brightness proxy & 0.00303 & -0.03524 & 0.00781 \\
Bright: Noisy uptake proxy & 0.01053 & -0.00598 & 0.01715 \\
Bright: Oracle uptake & 0.00124 & -0.00002 & 0.00217 \\
Bright: Interval midpoint & 0.02622 & -0.04791 & 0.00801 \\
\bottomrule\end{tabular}\end{table}
\begin{table}[htbp]\centering\small
\caption{Feasible interval coverage and width. Inversion always assumes a 15-degree angle.}\label{tab:int}
\begin{tabular}{lrrrr}\toprule
Condition / noise SD & Actual angle & Coverage (\%) & Native (\%) & Width \\
\midrule
Ref.: 0 & 15 & 100.00 & 100.00 & 0.05775 \\
Ref.: 0 & 12 & 100.00 & 100.00 & 0.06423 \\
Ref.: 0.0015 & 15 & 97.71 & 97.56 & 0.06077 \\
Ref.: 0.0015 & 12 & 97.74 & 97.52 & 0.06721 \\
Ref.: 0.004 & 15 & 97.69 & 97.58 & 0.06614 \\
Ref.: 0.004 & 12 & 97.64 & 97.22 & 0.07220 \\
Bright: 0 & 15 & 100.00 & 100.00 & 0.05928 \\
Bright: 0 & 12 & 100.00 & 100.00 & 0.06548 \\
Bright: 0.0015 & 15 & 97.66 & 97.66 & 0.06212 \\
Bright: 0.0015 & 12 & 97.68 & 97.58 & 0.06820 \\
Bright: 0.004 & 15 & 97.68 & 97.38 & 0.06697 \\
Bright: 0.004 & 12 & 97.68 & 97.40 & 0.07316 \\
\bottomrule\end{tabular}\end{table}
\begin{table}[htbp]\centering\small
\caption{Acquisition mismatch sensitivity at noise SD 0.0015. The oracle receives true synthetic uptake but uses the nominal inverse.}\label{tab:mismatch}
\begin{tabular}{lrrrr}\toprule
Condition / estimator & Angle & MAE & Native bias & Uptake MAE \\
\midrule
Ref.: Direct quadratic & 15 & 0.00184 & -0.00455 & 0.00902 \\
Ref.: Direct quadratic & 12 & 0.00272 & -0.00853 & 0.00751 \\
Ref.: Brightness proxy & 15 & 0.00183 & -0.00472 & 0.00799 \\
Ref.: Brightness proxy & 12 & 0.00272 & -0.00908 & 0.00702 \\
Ref.: Oracle uptake & 15 & 0.00124 & -0.00001 & 0.00216 \\
Ref.: Oracle uptake & 12 & 0.00138 & 0.00001 & 0.00567 \\
Bright: Direct quadratic & 15 & 0.00301 & -0.03402 & 0.00885 \\
Bright: Direct quadratic & 12 & 0.00392 & -0.03830 & 0.00762 \\
Bright: Brightness proxy & 15 & 0.00303 & -0.03524 & 0.00781 \\
Bright: Brightness proxy & 12 & 0.00394 & -0.03943 & 0.00713 \\
Bright: Oracle uptake & 15 & 0.00124 & -0.00002 & 0.00217 \\
Bright: Oracle uptake & 12 & 0.00139 & -0.00000 & 0.00566 \\
\bottomrule\end{tabular}\end{table}

\subsection{Regional error under brightness shift}
Table~\ref{tab:err} presents point estimation results for the nominal acquisition angle and moderate noise. In the reference population, the direct quadratic and brightness-proxy estimators both reduce global absolute error relative to identity. In the stress population, their global errors remain small (0.00301 and 0.00303, respectively), yet both suppress the native-bright region. The brightness-proxy signed error changes from $-0.00472$ to $-0.03524$. The direct estimator shows a similar shift from $-0.00455$ to $-0.03402$. The uptake-region error remains relatively low for both methods compared with identity. A method can therefore appear satisfactory by global and uptake-region metrics while still altering signal that is not caused by contrast enhancement.
\begin{figure}[htbp]\centering\includegraphics[width=\linewidth]{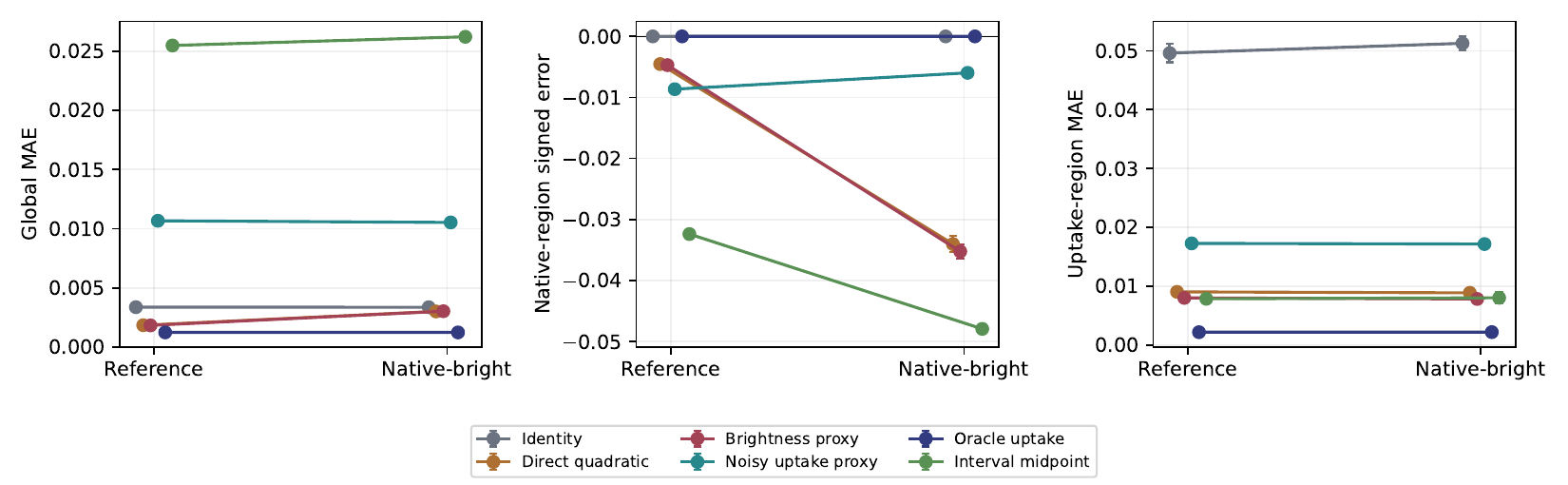}\caption{Global, native-region and uptake-region errors at the nominal angle and moderate signal noise. Error bars show standard deviations of the five seed-level mean errors.}\label{fig:err}\end{figure}

\subsection{Role of auxiliary uptake information}
The oracle with known concentration gives a much lower global error at the nominal angle, demonstrating the role of the missing physical variable in this simulator. At moderate noise, its global error is about 0.00124 in both native-bright settings. The noisy uptake comparator reduces the magnitude of native-region suppression relative to the brightness estimator under the stress condition, but incurs higher global absolute error because random concentration errors are introduced throughout the field. This comparison does not demonstrate that a particular auxiliary measurement would improve clinical synthesis. It demonstrates that the distribution and spatial specificity of error in an uptake estimate matter. Identity preserves native signal in expectation while retaining true enhancement, producing large uptake-region error. It is a useful control precisely because it makes no attempt to resolve the ambiguity.
\begin{figure}[htbp]\centering\includegraphics[width=.88\linewidth]{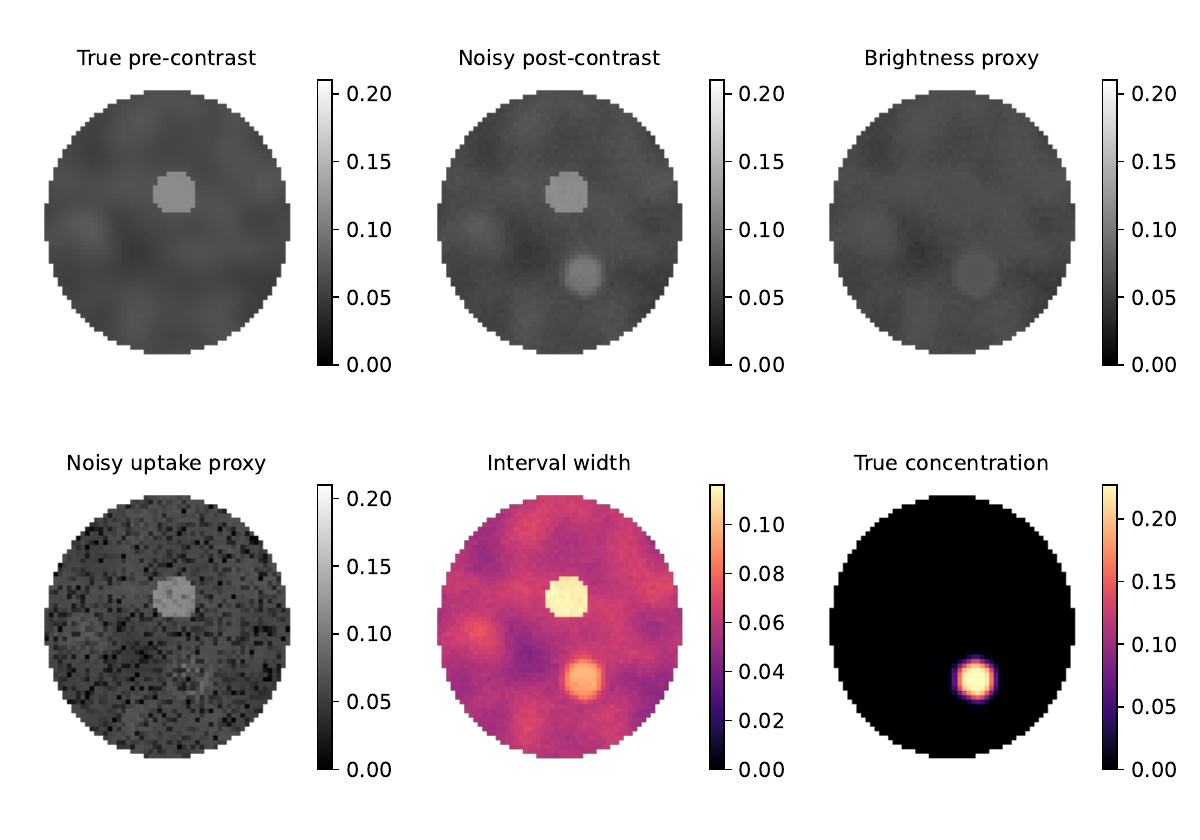}\caption{One simulated stress-case phantom (seed 601, moderate noise, nominal angle). Images are synthetic normalized signals, not clinical scans. The interval width and true concentration are shown on their own scales.}\label{fig:phantom}\end{figure}

\subsection{Coverage, interval width and acquisition mismatch}
Table~\ref{tab:int} shows the feasible-set evaluation. At the nominal angle and zero noise, the simulated concentration and rate constraints contain the true values and coverage is 100\%. At moderate noise in the stress condition, coverage is 97.66\%, with mean width 0.06212. The interval is intentionally conservative and is substantially wider than the global point-estimation errors. High coverage does not by itself identify the best point estimate: the midpoint has appreciable absolute error. With actual flip angle reduced to 12 degrees while inversion continues to use 15 degrees, the interval remains broad and empirical coverage is similar in this chosen simulator. This does not establish a theoretical coverage guarantee under mismatch, and the result should not be interpreted as showing invariance to acquisition conditions. Table~\ref{tab:mismatch} provides additional point-estimation results under the mismatch. The oracle can incur nonzero systematic errors despite access to the true concentration, since the inverse uses the wrong signal model. These observations underline the distinction between knowing one latent variable and knowing the measurement process itself.
\begin{figure}[htbp]\centering\includegraphics[width=.94\linewidth]{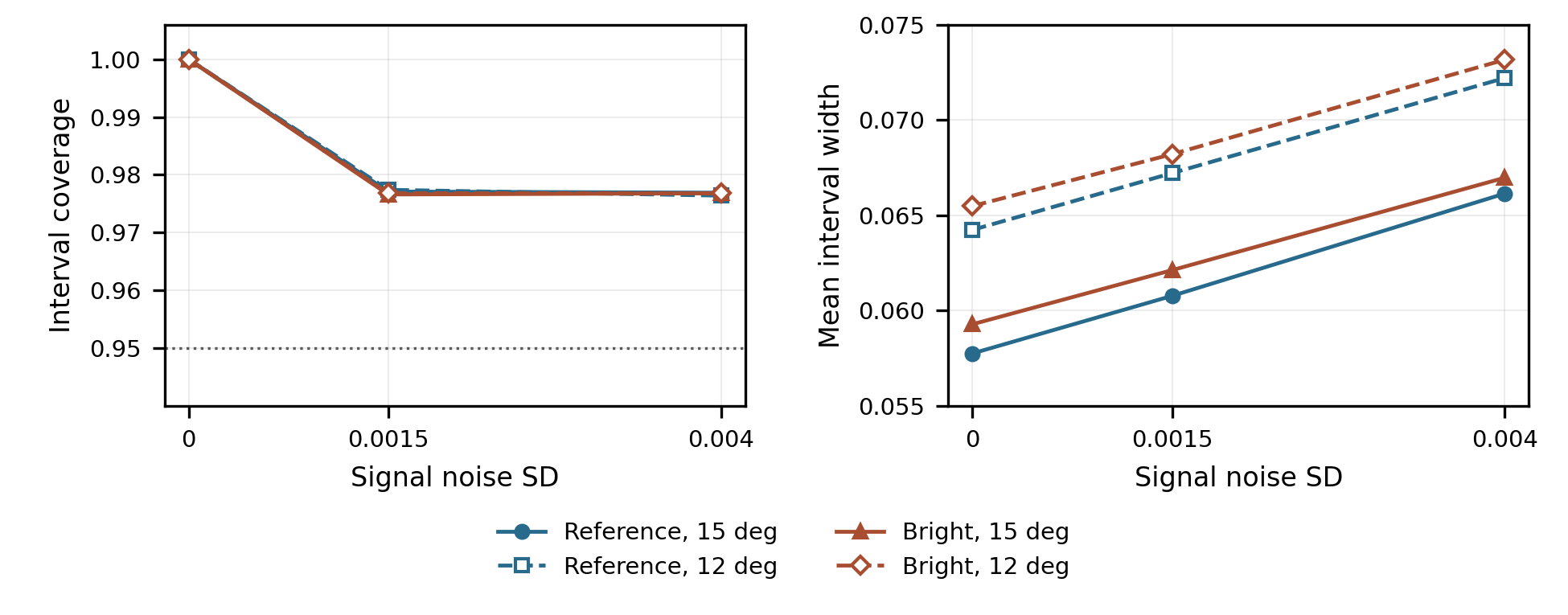}\caption{Feasible-set coverage and mean width as a function of noise, native brightness and actual flip angle. The horizontal line marks 0.95 for reference; it is not a model-mismatch guarantee.}\label{fig:int}\end{figure}

\FloatBarrier
\section{Discussion}
The principal observation is that a physically motivated inverse can remain underdetermined. In the idealized signal model, the post-contrast measurement specifies a total longitudinal relaxation rate. Separating it into native rate and uptake requires additional information. A brightness prior can be useful when brighter observations tend to correspond to uptake in the training population. It can fail when native brightness changes independently of concentration. The synthetic stress case makes this failure visible by increasing native relaxation in a region with exactly zero uptake. The fitted brightness-based estimator responds to the high signal by increasing inferred concentration and therefore decreasing reconstructed native signal. That mechanism is consistent with the observed signed regional error. It does not imply that all spatial or learned priors fail, nor does it measure the performance of the staged neural network that motivated the study.

The identity comparator reveals a competing requirement. Keeping the measured signal protects unchanged tissue but leaves enhancement intact in the uptake region. The direct and brightness-based mappings trade off these two goals. Whole-image absolute error may favor a method that performs well over the majority of the field while substantially altering the small native region. In a subtraction-based analysis, such suppression creates a positive apparent change in an area where the simulator specifies no contrast uptake. The study therefore supports reporting regional errors whenever the intended use involves local signal differences. In real imaging, identifying such regions requires suitable independent reference information; the known synthetic masks used here cannot simply be assumed available in practice.

The auxiliary-information comparisons also show why an additional estimate of uptake is not automatically beneficial. The noisy proxy introduces concentration error in background and native tissue, increasing global reconstruction error despite reducing native-region bias in the stress setting relative to the brightness proxy. The oracle, by contrast, isolates error due to noise and forward-model mismatch. The difference between these two reference cases indicates that the quality of auxiliary information and the way its error is distributed are essential. A useful clinical experiment would need to establish whether a feasible independent measurement or spatial model provides adequate uptake information without leaking the missing pre-contrast reference into the inference process. No such measurement is evaluated here.

The bounded inverse offers an alternative way of describing ambiguity. A broad interval can cover the true signal even when point prediction is biased; the width explicitly communicates that the measurement does not resolve the native and uptake contributions. Its center should not be treated as a maximum-likelihood or minimum-error solution because no probability distribution within the feasible set has been specified. The high empirical coverage observed under the selected flip-angle mismatch reflects the broad intervals and particular phantom distribution, not a universal property. Tightening constraints may improve resolution while reducing robustness to incorrect assumptions. A future evaluation could compare interval width and coverage under externally justified concentration bounds, jointly uncertain acquisition parameters and known signal-dependent noise. Such analyses should retain the distinction between deterministic feasibility and probabilistic uncertainty.

From the perspective of clinical evidence generation, the relevant question is not whether an image looks realistic but whether the estimated changes are traceable to measured evidence or to prior assumptions. The present result is a small analytic and computational example of this distinction. A clinically grounded synthesis study would require paired acquisition data, pathology-specific evaluation, assessment of native signal preservation and validation of downstream quantitative measures. It would also need to establish which claims are supported by actual acquisitions and which depend on a model-generated substitute.

\section{Limitations}
The phantoms are two-dimensional arrays with disks and smooth textures, not anatomically realistic MR images. The idealized spoiled gradient-echo model omits transverse relaxation, proton-density variation, spatial coil sensitivity, inversion recovery, partial volume, motion, and other factors relevant to clinical acquisitions. The noise is additive Gaussian in signal space rather than a general magnitude-MRI noise model. The chosen concentration bound and rate range are known simulator assumptions, not clinically validated bounds. The brightness proxy and direct mapping are quadratic regressions; no neural synthesis or segmentation system is trained. The native and uptake masks are known from simulation and are not inferred from images. The noisy concentration comparator is deliberately granted privileged synthetic information. Test phantoms are independently generated across conditions, so the comparison of condition means is descriptive rather than a paired case-level stress trajectory. No patient data, clinical diagnostic endpoint or external validation is included. The results cannot justify omitting a medically indicated acquisition.

\section{Analytical Interpretation and Supplementary Results}
\subsection{Sensitivity of the inverse to contrast information}
The ambiguity of the scalar signal can be made explicit through a local sensitivity calculation. For a fixed valid observation $z$ and assumed concentration $c$, define $F(z,c)=g_\alpha(h_\alpha(z)-r_1c)$ in the interior of the allowed rate domain. Differentiating the forward signal gives
\begin{equation}
 g'_\alpha(R)=\frac{T_R\sin\alpha(1-\cos\alpha)e^{-T_RR}}{(1-\cos\alpha\,e^{-T_RR})^2}>0.
\end{equation}
The chain rule and the inverse function theorem yield
\begin{align}
 \frac{\partial F}{\partial c}&=-r_1g'_\alpha(h_\alpha(z)-r_1c),\\
 \frac{\partial F}{\partial z}&=\frac{g'_\alpha(h_\alpha(z)-r_1c)}{g'_\alpha(h_\alpha(z))}.
\end{align}
Thus overestimating concentration decreases the inferred pre-contrast signal, provided neither clipping nor a change in acquisition parameters intervenes. This is a directional statement independent of the empirical polynomial estimator. In addition, the ratio of derivatives indicates that subtracting uptake in relaxation-rate space can amplify the effect of measurement perturbation in signal space. Near saturation the denominator becomes small, so even a modest signal perturbation may correspond to a considerable uncertainty in the inferred rate. Clipping protects numerical evaluations outside the assumed domain but does not add measurement information; it can introduce bias when an estimated rate reaches an endpoint.

A complementary non-identifiability example takes two native rates $R_a<R_b$ and chooses concentrations satisfying $c_a-c_b=(R_b-R_a)/r_1$. If both pairs obey the simulator bounds, the post-contrast signals are identical, while the true pre-contrast signals differ by $g_\alpha(R_b)-g_\alpha(R_a)$. For any point prediction $\widehat S$ made from this common observation, the triangle inequality implies that at least one of the two absolute errors is no smaller than half the signal difference. This lower bound applies to the intensity-only inverse, not to all possible spatial estimators with informative additional measurements. It formalizes the distinction between a physical model that accurately predicts the measurement and an inverse that uniquely recovers the source.

\subsection{Noise-stratified regional preservation}
Table~\ref{tab:noise} supplements the primary regional comparison by retaining the noise-free and higher-noise conditions rather than restricting attention to the intermediate noise level. These summaries are calculated from the archived simulation metrics, averaging phantom-level scores within seed and then averaging seed means. The RMSE is the average of phantom-level root mean square errors, not the square root of a pooled mean squared error. The native bias SD reflects variability of seed-level means; it is not a pixel-level standard error. The table excludes the interval midpoint because its construction is designed to summarize a feasible range rather than optimize a point prediction.

\begin{table}[htbp]\centering\small
\caption{Post hoc noise-stratified results for the native-bright condition at the nominal angle. Values are normalized signal units; SD is the standard deviation of five seed means.}\label{tab:noise}
\begin{tabular}{llrrrr}\toprule
Noise SD & Estimator & MAE & RMSE & Native bias & Bias SD \\
\midrule
0 & Identity & 0.00246 & 0.01059 & 0.00000 & 0.00000 \\
0 & Direct quadratic & 0.00263 & 0.00752 & -0.03461 & 0.00217 \\
0 & Brightness proxy & 0.00234 & 0.00763 & -0.03580 & 0.00204 \\
0 & Noisy uptake proxy & 0.01001 & 0.01742 & -0.00609 & 0.00019 \\
0 & Oracle uptake & 0.00000 & 0.00000 & 0.00000 & 0.00000 \\
0.0015 & Identity & 0.00336 & 0.01028 & -0.00002 & 0.00003 \\
0.0015 & Direct quadratic & 0.00301 & 0.00735 & -0.03402 & 0.00129 \\
0.0015 & Brightness proxy & 0.00303 & 0.00750 & -0.03524 & 0.00123 \\
0.0015 & Noisy uptake proxy & 0.01053 & 0.01743 & -0.00598 & 0.00022 \\
0.0015 & Oracle uptake & 0.00124 & 0.00157 & -0.00002 & 0.00003 \\
0.004 & Identity & 0.00529 & 0.01099 & 0.00002 & 0.00005 \\
0.004 & Direct quadratic & 0.00440 & 0.00808 & -0.03455 & 0.00117 \\
0.004 & Brightness proxy & 0.00458 & 0.00832 & -0.03570 & 0.00118 \\
0.004 & Noisy uptake proxy & 0.01167 & 0.01792 & -0.00611 & 0.00025 \\
0.004 & Oracle uptake & 0.00330 & 0.00419 & 0.00002 & 0.00005 \\
\bottomrule\end{tabular}\end{table}

The persistence of negative native bias for the fitted brightness proxy even in the noiseless condition separates ambiguity in the inverse from simple measurement degradation. The oracle has access to information unavailable to an intensity-only method and therefore serves as a diagnostic of the role of missing uptake rather than a fair deployment competitor. As signal noise increases, point-estimation error may change in addition to any systematic bias caused by the learned concentration mapping. Comparing the signed native error with the nonnegative whole-field metrics provides complementary evidence: a regional reduction can persist even when error averaged across the field remains small. No noise condition is used to tune the fitted regressions on the test set. This supplementary table is a post hoc summary of the same experiment, not an independent validation dataset.

\subsection{Measurement fidelity and clinically meaningful evidence}
Research on learned imaging inverse problems has demonstrated that plausible reconstructions may be unstable to small perturbations or may miss structures \cite{antun}. The analysis of the accuracy--stability trade-off and null-space ambiguity in inverse problems further emphasizes that a learned prior cannot resolve every missing measurement component without assumptions \cite{kernel}. These studies concern general inverse problems, including image reconstruction, and are distinct from the present scalar relaxation-rate ambiguity. In this setting, two different tissue and concentration combinations can have exactly the same noiseless signal, rather than merely producing measurements that are close. A stable reconstruction mapping can therefore still have systematic regional error. Stability alone is insufficient to show that the original information has been recovered.

The distinction suggests several complementary evaluation targets for future synthesis research. First, preservation of regions with little or no true enhancement should be tested using an independently acquired reference, rather than inferred from brightness alone. Second, regional uptake estimates should be assessed against paired scans and suitable registration, with uncertainty in those measurements recorded. Third, a downstream subtraction or quantification analysis should measure the effect of the synthesized baseline on the quantity of interest. The present experiment directly addresses only a simplified version of the first two issues using known simulated masks and concentrations; it does not demonstrate downstream diagnostic utility. These evaluation targets complement visual fidelity and structural similarity, particularly when a generated image is intended as quantitative evidence rather than as a purely illustrative reconstruction.

\section{Conclusion}
Pre-contrast signal estimation from a post-contrast measurement is non-identifiable under an idealized spoiled gradient-echo model unless the native relaxation rate or contrast uptake is constrained. In a controlled synthetic experiment, an intensity-based uptake proxy reduces enhancement-related error yet suppresses native-bright signal under a shift in native tissue properties. Global absolute error alone does not reveal the magnitude of this regional bias. A bounded inverse makes the remaining ambiguity explicit, but broad intervals and imperfect acquisition assumptions limit their interpretability. These findings motivate regional evidence-preservation tests and explicit uncertainty analysis in future MRI synthesis evaluations. They are restricted to the specified simulator and do not establish clinical performance or interchangeability with measured pre-contrast images.

\section*{Declarations}

\textbf{Ethics approval and consent to participate.}
Not applicable. This study uses exclusively synthetic data
and does not involve human or animal participants, patient
records, clinical images, or medical datasets.

\textbf{Consent for publication.}
Not applicable.
\textbf{Data and code availability.}
The reproducibility archive contains the synthetic MRI
phantom generator, physics-based signal simulation code,
reconstruction and estimation algorithms, feasible-interval
analysis code, numerical results, statistical summaries,
and figure generation scripts. All synthetic data can be
regenerated using the specified simulation parameters and
random seeds. No external datasets are required to reproduce
the experiments.

\textbf{Competing interests.}
The authors declare that they have no competing interests.

\textbf{Funding.}
This research received no external funding.

\end{document}